\IfFileExists{IEEEtran.cls}{%
  \documentclass[conference]{IEEEtran}\def\usingieeetran{}%
}{
  \documentclass[10pt,twocolumn,letterpaper]{article}%
}
\ifdefined\usingieeetran\else
  \usepackage[margin=0.75in,columnsep=0.25in]{geometry}
  \usepackage{times}
  \newcommand{\IEEEauthorblockN}[1]{#1\\}
  \newcommand{\IEEEauthorblockA}[1]{{\small #1}}
  \newenvironment{IEEEkeywords}{\par\noindent\textbf{\textit{Index Terms}}---}{\par}
\fi
\usepackage[T1]{fontenc}
\usepackage{amsmath,amssymb}
\usepackage{graphicx}
\usepackage{booktabs,multirow}
\usepackage[table]{xcolor}
\usepackage{algorithm}
\usepackage[noend]{algpseudocode}
\usepackage{tikz}
\usetikzlibrary{calc,positioning,arrows.meta}
\usepackage{pifont}
\usepackage{cite}
\usepackage{url}
\usepackage[hidelinks]{hyperref}
\usepackage[capitalise,nameinlink]{cleveref}

\definecolor{hblue}{HTML}{2A78D6}
\definecolor{lsrblue}{HTML}{4B8FE0}
\definecolor{treegreen}{HTML}{008300}
\newcommand{\cmark}{\textcolor{treegreen}{\ding{51}}}
\newcommand{\xmark}{\textcolor{black!45}{\ding{55}}}

\DeclareRobustCommand{\HSRT}{H\nobreakdash-SRT}
\DeclareRobustCommand{\ESRT}{E\nobreakdash-SRT}
\DeclareRobustCommand{\ISRT}{I\nobreakdash-SRT}
\algnewcommand\algorithmicinput{\textbf{Input:}}
\algnewcommand\Input{\item[\algorithmicinput]}
\algrenewcommand\algorithmiccomment[1]{\hfill{\color{black!55}\(\triangleright\) #1}}


\newcommand{\EOneWins}{11}
\newcommand{\ETwoWins}{4}
\newcommand{\EThreeWins}{12}
\newcommand{\NHeldRuns}{1440}
\newcommand{\NHeldSeeds}{20}
\newcommand{\CovH}{95.2}

\newcommand{\FailH}{17}
\newcommand{\CovE}{67.5}

\newcommand{\FailE}{72}
\newcommand{\CovS}{73.5}

\newcommand{\FailS}{62}
\newcommand{\CovF}{99.9}

\newcommand{\FailF}{0}
\newcommand{\CovHng}{74.7}

\newcommand{\CovHp}{66.7}

\newcommand{\FvsHtime}{1.9}
\newcommand{\WHOnePct}{-7.8}
\newcommand{\WHOneBoth}{15}

\newcommand{\WHTwoPct}{-8.0}
\newcommand{\WHTwoBoth}{17}
\newcommand{\WHTwoP}{0.0005}

\newcommand{\DevECov}{88.7}
\newcommand{\DevEET}{15.4}
\newcommand{\DevEFail}{34}
\newcommand{\DevICov}{90.0}
\newcommand{\DevIET}{14.9}
\newcommand{\DevIFail}{28}
\newcommand{\DevHCov}{99.7}
\newcommand{\DevHET}{16.3}

\newcommand{\DevHngCov}{94.7}

\newcommand{\DevFCov}{99.9}
\newcommand{\DevFET}{26.6}

\newcommand{\NDevRuns}{576}
\newcommand{\DevEMinCov}{8.4}

\newcommand{\DevHHitRate}{21}

\begin{document}

\title{A Map-Aware Hybrid Backtracking Strategy for
	Random-Tree-Based Robotic Exploration}

\author{\IEEEauthorblockN{Haitham El-Hussieny}
	\IEEEauthorblockA{\textit{Department of Mechatronics and Robotics Engineering}\\\textit{Egypt-Japan University of Science and Technology (E-JUST)}\\
		Alexandria, Egypt\\
		haitham.elhussieny@ejust.edu.eg}}
\maketitle

\begin{abstract}
Sensor-based Random Tree (SRT) exploration builds a tree of visited configurations and, when no new configuration can be reached, backtracks through its parents. An earlier enhancement (\ESRT) replaced this walk with a shortest path to the first ancestor whose estimated information gain exceeds a threshold, and reported time savings of up to 30\,\%. We re-implement both methods for a TurtleBot3 Burger with its 360$^\circ$ LDS-01 lidar and identify why \ESRT{}'s savings partly come from stopping early: rooms that the robot observes through a doorway fall inside the safe regions of corridor nodes, so the SRT validity rule leaves no admissible candidate and the robot returns home with whole rooms unexplored. A first remedy, global utility-based node selection, appeared faster only because it also stopped earlier and was slower at equal completeness. We therefore propose \HSRT{}, a hybrid that keeps \ESRT{}'s local ancestor search, falls back to the nearest informative node anywhere in the tree, scores nodes with a cached, occlusion-aware lookahead gain on the occupancy map, and admits candidates inside other safe regions when the map predicts unseen space. In a pre-registered test on four unseen environments, three sensor ranges and \NHeldSeeds{} paired seeds (\NHeldRuns{} runs), \HSRT{} covered more than \ESRT{} in \EOneWins{} of 12 conditions and reached 90\,\% coverage sooner in \EThreeWins{} of 12 (mean coverage \CovH\,\% vs.\ \CovE\,\%). It was faster than basic SRT at non-inferior coverage in only \ETwoWins{} of 12, and a frontier planner remains more complete at $\FvsHtime\times$ the time. We also show that the single exploration metric proposed with \ESRT{} is invariant to its weights.
\end{abstract}


\section{Introduction}
Exploring an unknown building quickly matters for search and rescue, inspection and mapping. Randomized, sensor-based methods such as the Sensor-based Random Tree (SRT)~\cite{oriolo2004srt} are attractive because they are simple, need no global frontier extraction, and produce a roadmap of safe configurations as a by-product. Their weak point is \emph{backtracking}: when no new configuration is valid, SRT returns to the parent node and tries again, revisiting large parts of the tree.

El-Hussieny \emph{et al.}~\cite{elhussieny2013} proposed an Enhanced SRT (\ESRT) that walks the ancestors \emph{by computation}, picks the first one whose ray-cast information gain exceeds a threshold, and drives there on a shortest path. In a Webots study it reduced exploration time by up to 30\,\% at similar coverage. This paper started as an extension of that work and ended with a different message. Our contributions are:
\begin{enumerate}
\item A failure analysis of SRT-family backtracking on a realistic platform (TurtleBot3 Burger, LDS-01 lidar). The dominant failure is a \emph{doorway trap} in the SRT validity rule (\cref{fig:doorway}) that makes \ESRT{} terminate with rooms unexplored; its time savings are therefore confounded with lower completeness.
\item A negative result: global, utility-weighted node selection (\ISRT) looks faster only because it stops earlier; at equal completeness it was 10\,\% and 28\,\% slower than \ESRT{} (median) in the two open development worlds (\cref{tab:isrt}).
\item \HSRT{}, a hybrid backtracking strategy with a cached, occlusion-aware lookahead gain and map-relaxed guided expansion (\cref{alg:hsrt,alg:select,alg:gain}).
\item An evaluation protocol for randomized exploration---paired seeds, development/held-out split, pre-registered endpoints~\cite{nosek2018preregistration} with Holm-corrected Wilcoxon tests---and an audit of the exploration metric of~\cite{elhussieny2013}.
\item An open implementation with a MuJoCo~\cite{todorov2012mujoco} model of the robot and lidar and an equivalent planar backend.
\end{enumerate}

\section{Related Work}
\emph{Frontier-based} exploration drives the robot to the boundary between known free and unknown space~\cite{yamauchi1997frontier}; next-best-view formulations trade expected information against travel cost~\cite{gonzalez2002nbv}. Comparative studies stress that information-gain estimates and evaluation metrics strongly affect conclusions~\cite{amigoni2008experimental,holz2010evaluating,julia2012comparison}. Sampling-based explorers grow random trees toward unexplored space, from SRT~\cite{oriolo2004srt} and its frontier-biased variant FB-SRT~\cite{freda2005fbsrt} to RRT-based 2D~\cite{umari2017rrt} and receding-horizon 3D planners~\cite{bircher2016nbvp,cao2021tare}. Several works target SRT backtracking directly: the Sensor-based Random Graph adds bridges between nodes~\cite{franchi2009srg}, Kim \emph{et al.} plan shortcuts to frontier nodes~\cite{kim2012backtracking}, and \ESRT{} approaches the first informative ancestor~\cite{elhussieny2013}. None of these, to our knowledge, reports completeness-matched comparisons or tests on held-out environments. Beyond exploration, predictive and demonstration-based planners have also been developed for other robot morphologies, such as model predictive growth control of plant-inspired soft growing robots~\cite{elhussieny2023plant} and learning-from-demonstration motion planning for continuum robots~\cite{seleem2018continuum}.

\section{Background: SRT and \ESRT}\label{sec:background}
SRT~\cite{oriolo2004srt} stores a tree $\mathcal{T}$ of configurations $q_i$, each with a \emph{local safe region} (LSR) $\mathcal{S}(q_i)$, the star-shaped polygon spanned by the range readings truncated at the perceptual range $R$. In the forward step, a random direction $\theta$ is drawn and the candidate $q_{\mathrm{cand}}=q_i+\alpha\, r(\theta)\,[\cos\theta,\sin\theta]^\top$ is accepted if
\begin{equation}
\textsc{Valid}(q_{\mathrm{cand}}):\ \|q_{\mathrm{cand}}-q_i\|\ge d_{\min}\,\wedge\, q_{\mathrm{cand}}\notin \textstyle\bigcup_{j\neq i}\mathcal{S}(q_j) \label{eq:valid}
\end{equation}
After $I_{\max}$ failed draws, SRT moves to the parent and retries. \ESRT{}~\cite{elhussieny2013} instead evaluates the ancestors in order with a ray-casting gain $G_{\mathrm{p}}(n)$, the number of configurations on $n$'s scan rays at distances in $[d_{\min},\alpha r]$ that satisfy~\eqref{eq:valid}, and approaches the first ancestor with $G_{\mathrm{p}}\ge G_{\mathrm{th}}$ on a shortest path; if none exists it returns to $q_{\mathrm{init}}$ (\cref{alg:esrt}). We use the original parameters $\alpha=0.9$, $d_{\min}=0.7$\,m and $G_{\mathrm{th}}=100R$ (the paper sets 100 at $R=1$\,m and states proportionality to $R$).

\begin{algorithm}[t]
\caption{Backtracking of SRT~\cite{oriolo2004srt} and \ESRT~\cite{elhussieny2013}}\label{alg:esrt}
\begin{algorithmic}[1]
\Input current node $q_{\mathrm{curr}}$ with no valid candidate
\If{SRT} \State \textsc{MoveTo}$(q_{\mathrm{curr}}.\mathit{parent})$; retry forward step \EndIf
\State $n \gets q_{\mathrm{curr}}.\mathit{parent}$ \Comment{\ESRT}
\While{$n\neq\varnothing$}
  \If{$G_{\mathrm{p}}(n)\ge G_{\mathrm{th}}$} \State \textsc{Approach}$(n)$; \Return $n$ \EndIf
  \State $n\gets n.\mathit{parent}$
\EndWhile
\State \textsc{Approach}$(q_{\mathrm{init}})$ \Comment{home; exploration ends}
\end{algorithmic}
\end{algorithm}

\section{Failure Analysis}\label{sec:analysis}
\subsection{Ancestors only, first above threshold}
\cref{alg:esrt} tests only ancestors and stops at the \emph{first} that qualifies. Informative nodes on sibling branches are never considered, and travel cost is ignored. This motivated our first extension, \ISRT{}, which searches the whole tree and maximizes the utility $G(n)\,e^{-\lambda\,d(n)}$~\cite{gonzalez2002nbv}, where $d(n)$ is the planned path length.

\subsection{The doorway trap}
\begin{figure}[t]
\centering
\resizebox{\columnwidth}{!}{
\begin{tikzpicture}[x=0.6cm,y=0.6cm,>=stealth, font=\scriptsize]
  \fill[black!13] (0,3.15) rectangle (6.4,7.4);
  \begin{scope}
    \clip (0,3.17) rectangle (6.4,6.3);
    \foreach \x/\y in {0.8/1.5, 2.2/1.4, 4.2/1.5} {
      \fill[lsrblue, opacity=0.22] (\x,\y) -- ($(\x,\y)!12!(2.55,3.1)$) -- ($(\x,\y)!12!(3.45,3.1)$) -- cycle;
    }
  \end{scope}
  \draw[hblue, line width=1.1pt, dash pattern=on 3pt off 2pt] (0.15,6.3) -- (6.25,6.3);
  \draw[line width=1.4pt] (0,0) -- (11.0,0);
  \draw[line width=1.4pt] (0,3.1) -- (2.55,3.1) (3.45,3.1) -- (11.0,3.1);
  \draw[line width=1.4pt] (0,0) -- (0,7.4) -- (6.4,7.4) -- (6.4,3.1);
  \draw[treegreen, thick] (0.8,1.5) -- (2.2,1.4) -- (4.2,1.5) -- (6.1,1.3) -- (8.0,1.6) -- (9.9,1.4);
  \foreach \p in {(0.8,1.5),(2.2,1.4),(4.2,1.5),(6.1,1.3),(8.0,1.6),(9.9,1.4)}
     \fill[treegreen] \p circle (2.2pt);
  \node[treegreen!70!black, anchor=north] at (2.2,1.25) {$q_i$};
  \node[treegreen!70!black, anchor=north] at (4.2,1.35) {$q_j$};
  \draw[->, red!75!black] (2.2,1.4) -- (2.97,3.62);
  \fill[red!75!black] (3.0,3.7) circle (2.3pt);
  \draw[red!75!black, thick] (2.82,3.52) -- (3.18,3.88) (2.82,3.88) -- (3.18,3.52);
  \draw[red!75!black, thin] (3.2,3.75) -- (7.0,4.05);
  \node[red!75!black, anchor=west, align=left] at (7.0,4.1) {candidate of $q_i$ lies in $\mathcal{S}(q_j)$\\$\Rightarrow$ \textsc{Valid} fails};
  \draw[hblue, thin] (6.25,6.3) -- (7.0,6.5);
  \node[hblue, anchor=west, align=left] at (7.0,6.5) {frontier still in the\\occupancy map};
  \fill[lsrblue, opacity=0.35] (7.05,5.15) rectangle (7.55,5.45);
  \node[anchor=west] at (7.6,5.3) {LSRs seen through door};
  \node[black!60] at (1.3,6.85) {unknown room};
  \node[anchor=south] at (8.9,0.15) {corridor};
  \node[anchor=north, font=\scriptsize\itshape] at (5.5,-0.1) {door width 1\,m; LSRs truncated at range $R$};
\end{tikzpicture}}
\caption{The doorway trap. LSRs of corridor nodes (blue) reach into the room through the door; any candidate entering the room lies inside another LSR and fails \textsc{Valid}~\eqref{eq:valid}, although the occupancy map still contains a frontier (dashed). SRT and \ESRT{} then return home with the room unexplored.}
\label{fig:doorway}
\end{figure}
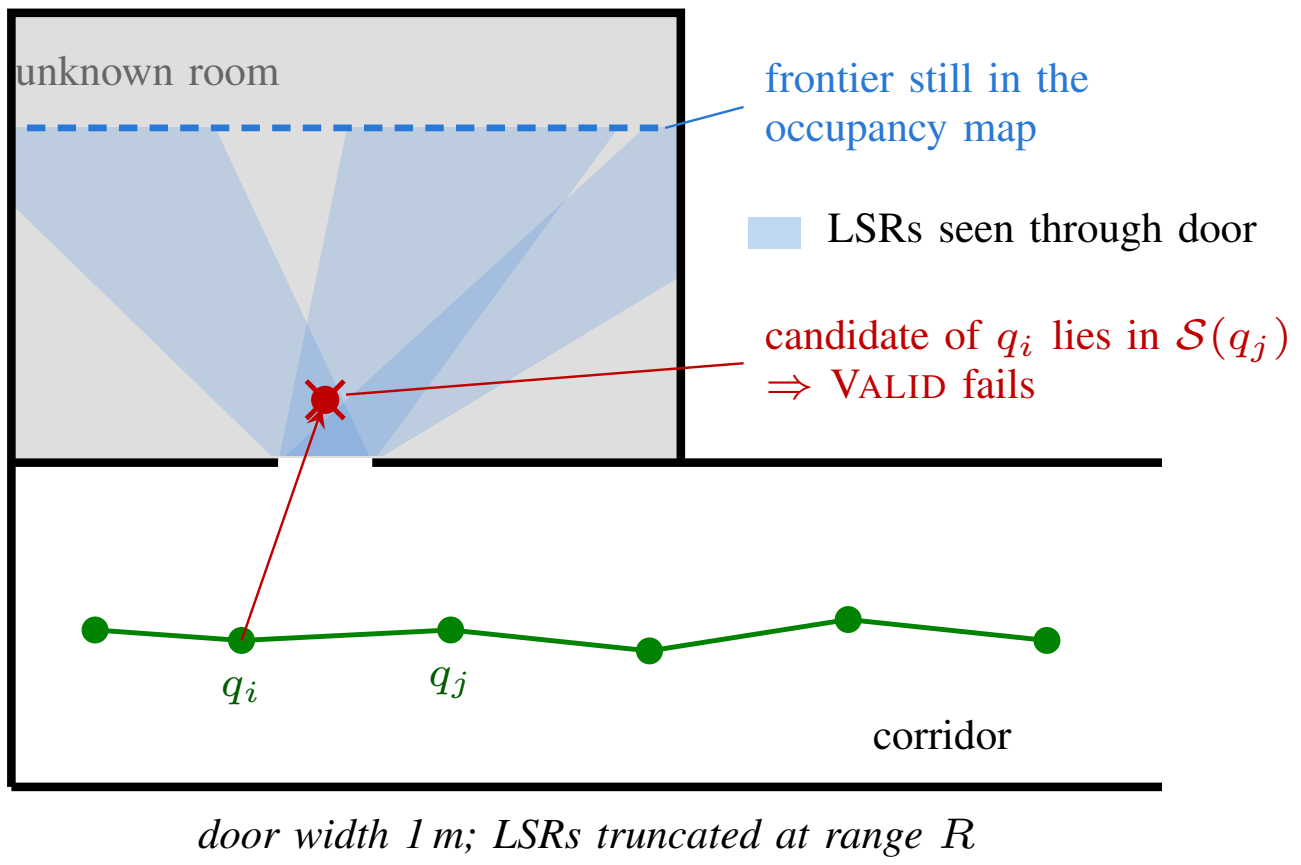

On our development environments \ESRT{} stopped with as little as \DevEMinCov\,\% coverage. The cause is \eqref{eq:valid}, not the ancestor restriction: when the robot passes a doorway, the LSRs of corridor nodes extend through the opening into the room (\cref{fig:doorway}). Every candidate that would enter the room lies in another node's LSR and is rejected, so $G_{\mathrm{p}}=0$ for all nodes even though the occupancy map shows unknown space beyond the observed wedge. Basic SRT occasionally escapes by repeated random retries; \ESRT{} declares exploration complete. The trap grows with $R$, because longer rays push corridor LSRs deeper into rooms. Evidence: a variant of \HSRT{} that changes only the selection rule but keeps $G_{\mathrm{p}}$ (\HSRT-p) performed almost exactly like \ESRT{} on the held-out worlds (mean coverage \CovHp\,\% vs.\ \CovE\,\%): when \ESRT{} gave up, almost no node anywhere in the tree passed the threshold.

\subsection{Completeness confounds time}
A method that stops earlier finishes sooner. \cref{tab:isrt} shows this for \ISRT{} in the two open development worlds at $R=3.5$\,m: with its default stopping floor (proportional to the sensor disc, $\propto R^2$) it appeared faster than \ESRT{}, but when forced to the same completeness with a fixed 0.1\,m$^2$ floor it became slower. Comparisons in this paper therefore either fix completeness or report time to a fixed coverage level (T90).

\begin{table}[t]
\centering
\caption{\ISRT{} vs.\ \ESRT{} at $R=3.5$\,m, 8 seeds: the apparent speed-up disappears at equal completeness. $\Delta$: median paired time change vs.\ \ESRT.}
\label{tab:isrt}
\setlength{\tabcolsep}{2.6pt}\small
\begin{tabular}{@{}lcc ccc ccc@{}}
\toprule
& \multicolumn{2}{c}{\ESRT} & \multicolumn{3}{c}{\ISRT{}, $R^2$ floor} & \multicolumn{3}{c}{\ISRT{}, fixed floor}\\
\cmidrule(lr){2-3}\cmidrule(lr){4-6}\cmidrule(l){7-9}
World & C\,[\%] & min & C\,[\%] & min & $\Delta$\,[\%] & C\,[\%] & min & $\Delta$\,[\%]\\
\midrule
Clutter & 99.8 & 8.6 & 98.8 & 6.5 & -24 & 99.9 & 10.8 & +28 \\
Hall & 99.9 & 9.2 & 99.4 & 7.2 & -23 & 100.0 & 10.4 & +10 \\ 
\bottomrule
\end{tabular}
\end{table}

\subsection{The single exploration metric}
\cite{elhussieny2013} proposes $\mathrm{EM}=w_c C/(w_t ET_n\cdot w_d TD_n\cdot w_f N_n)$ with times, distances and node counts normalized by an ideal sweep. Because the weights enter as a single multiplicative constant $w_c/(w_t w_d w_f)$, they cannot change any ranking; weighting would require exponents. Moreover, at constant speed $ET_n$ and $TD_n$ are nearly collinear, so EM effectively penalizes time twice. Recomputing EM from the published Table~I with the stated normalization (100\,m, 105\,s, 102 or 51 nodes) reproduces the $R=1$\,m values but not the $R=2$\,m values (\cref{tab:em}). We therefore report coverage, time and T90 separately.

\begin{table}[t]
\centering
\caption{Recomputing EM from Table~I of~\cite{elhussieny2013}.}
\label{tab:em}
\setlength{\tabcolsep}{2.6pt}\small
\begin{tabular}{@{}clrrrrrr@{}}
\toprule
$R$ & Strategy & ET\,[s] & TD\,[m] & $N$ & $C$\,[\%] & EM$_{\text{pub}}$ & EM$_{\text{re}}$\\
\midrule
1 & Basic SRT & 536 & 336.5 & 193 & 97.2 & 2.99 & 2.99 \\
1 & Enhanced SRT & 360 & 217.7 & 182 & 97.1 & 7.29 & 7.29 \\
2 & Basic SRT & 281 & 180.06 & 52 & 99.0 & 5.98 & 20.15 \\
2 & Enhanced SRT & 237 & 146.95 & 50 & 98.5 & 14.58 & 30.29 \\ 
\bottomrule
\end{tabular}
\end{table}

\begin{table*}[t]
\centering
\caption{Development worlds, 8 seeds: mean coverage [\%] and exploration time [min]. Used for design only.}
\label{tab:dev}
\setlength{\tabcolsep}{3.4pt}
\begin{tabular}{@{}lc cccccc cccccc@{}}
\toprule
& & \multicolumn{6}{c}{Coverage $C$ [\%]} & \multicolumn{6}{c}{Exploration time [min]}\\
\cmidrule(lr){3-8}\cmidrule(l){9-14}
World & $R$ & SRT & \ESRT & \ISRT & \HSRT-ng & \HSRT & Frontier & SRT & \ESRT & \ISRT & \HSRT-ng & \HSRT & Frontier\\
\midrule
Paper-L & 1 & 100.0 & 99.9 & 99.9 & 99.8 & 99.7 & 100.0 & 35.5 & 25.2 & 26.8 & 23.6 & 23.3 & 24.7 \\
Paper-L & 2 & 82.4 & 87.5 & 99.0 & 94.6 & 100.0 & 99.9 & 15.3 & 13.5 & 13.3 & 12.9 & 13.7 & 19.0 \\
Paper-L & 3.5 & 82.7 & 65.7 & 76.8 & 96.8 & 99.9 & 99.9 & 11.9 & 7.2 & 7.3 & 11.0 & 10.9 & 32.2 \\
\midrule
Office & 1 & 74.0 & 62.4 & 58.4 & 74.8 & 99.7 & 100.0 & 32.8 & 19.4 & 21.6 & 22.9 & 30.1 & 34.8 \\
Office & 2 & 81.7 & 63.2 & 80.4 & 82.4 & 99.9 & 99.9 & 20.1 & 12.9 & 14.5 & 14.4 & 18.1 & 29.1 \\
Office & 3.5 & 68.7 & 86.3 & 67.4 & 88.6 & 98.0 & 99.8 & 14.2 & 13.9 & 9.6 & 13.8 & 15.8 & 57.4 \\
\midrule
Hall & 1 & 100.0 & 99.9 & 99.9 & 99.6 & 99.7 & 100.0 & 39.5 & 26.7 & 27.2 & 24.5 & 24.3 & 25.7 \\
Hall & 2 & 100.0 & 100.0 & 99.8 & 99.9 & 99.9 & 100.0 & 19.4 & 15.2 & 12.5 & 12.8 & 12.5 & 14.5 \\
Hall & 3.5 & 100.0 & 99.9 & 99.4 & 100.0 & 100.0 & 99.9 & 13.4 & 9.2 & 7.2 & 9.8 & 9.1 & 22.4 \\
\midrule
Clutter & 1 & 100.0 & 99.8 & 99.9 & 99.7 & 99.7 & 100.0 & 29.2 & 21.1 & 22.0 & 19.1 & 18.4 & 20.9 \\
Clutter & 2 & 99.9 & 99.9 & 99.9 & 99.9 & 100.0 & 99.9 & 15.2 & 11.7 & 9.9 & 10.5 & 10.5 & 15.5 \\
Clutter & 3.5 & 99.9 & 99.8 & 98.8 & 99.9 & 100.0 & 99.9 & 11.9 & 8.6 & 6.5 & 9.3 & 9.5 & 23.3 \\ 
\bottomrule
\end{tabular}
\end{table*}

\section{\HSRT: Hybrid, Map-Aware Backtracking}\label{sec:method}
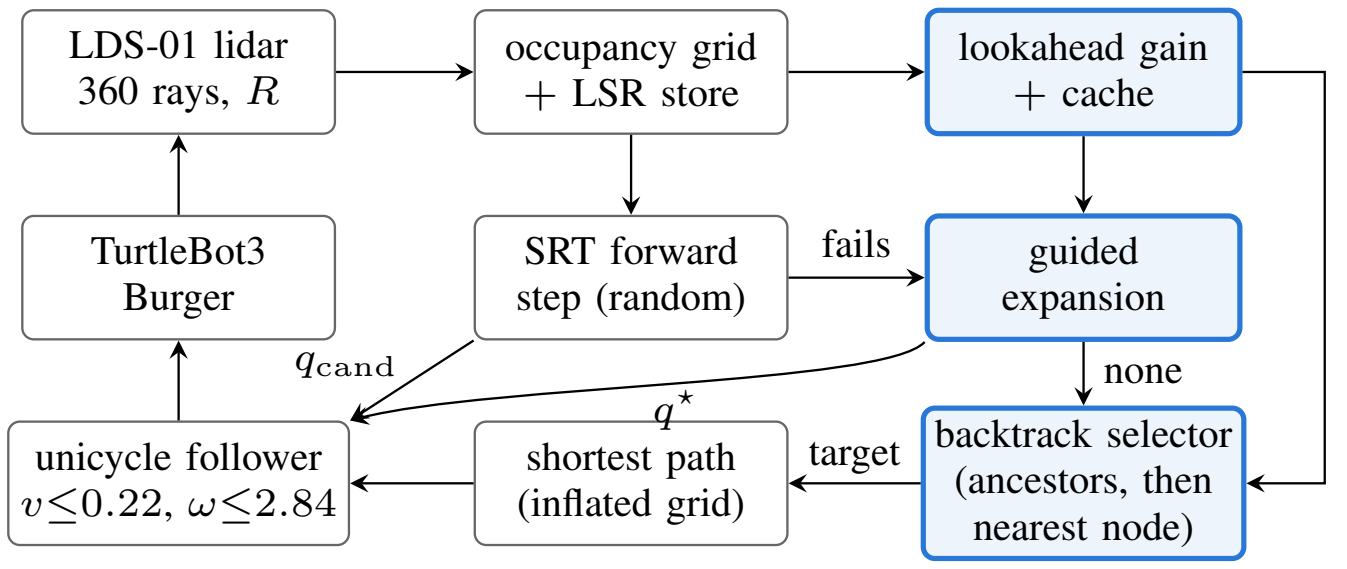
\begin{figure}[t]
\centering
\resizebox{\columnwidth}{!}{
\begin{tikzpicture}[font=\scriptsize, >=stealth,
  blk/.style={draw=black!60, rounded corners=2pt, align=center, minimum height=7.5mm, minimum width=19mm, inner sep=2pt, fill=white},
  new/.style={blk, draw=hblue, line width=0.9pt, fill=hblue!8}]
  \node[blk] (lidar) at (0,0) {LDS-01 lidar\\360 rays, $R$};
  \node[blk] (map) at (2.75,0) {occupancy grid\\$+$ LSR store};
  \node[new] (gain) at (5.5,0) {lookahead gain\\$+$ cache};
  \node[blk] (fwd) at (2.75,-1.25) {SRT forward\\step (random)};
  \node[new] (guide) at (5.5,-1.25) {guided\\expansion};
  \node[new] (bt) at (5.5,-2.5) {backtrack selector\\(ancestors, then\\nearest node)};
  \node[blk] (plan) at (2.75,-2.5) {shortest path\\(inflated grid)};
  \node[blk] (ctrl) at (0,-2.5) {unicycle follower\\$v{\le}0.22$, $\omega{\le}2.84$};
  \node[blk] (robot) at (0,-1.25) {TurtleBot3\\Burger};
  \draw[->] (lidar) -- (map);
  \draw[->] (map) -- (gain);
  \draw[->] (map) -- (fwd);
  \draw[->] (fwd) -- node[above] {fails} (guide);
  \draw[->] (gain) -- (guide);
  \draw[->] (guide) -- node[right] {none} (bt);
  \draw[->] (gain.east) -- ++(5mm,0) |- (bt.east);
  \draw[->] (bt) -- node[above, inner sep=1.5pt] {target} (plan);
  \draw[->] (plan) -- (ctrl);
  \draw[->] (fwd.south west) -- node[above left, inner sep=1pt, pos=0.55] {$q_{\mathrm{cand}}$} (ctrl.north east);
  \draw[->] (guide.south west) .. controls (4.3,-1.9) and (1.9,-1.9) .. node[pos=0.5, below, inner sep=1pt] {$q^\star$} (ctrl.north east);
  \draw[->] (ctrl) -- (robot);
  \draw[->] (robot) -- (lidar);
\end{tikzpicture}}
\caption{\HSRT{} on the TurtleBot3 Burger. Blue blocks are new; the SRT forward step and its validity rule are unchanged.}
\label{fig:system}
\end{figure}

\HSRT{} keeps SRT's random forward step and changes what happens when it fails (\cref{fig:system}).

\subsection{Selection: ancestors first, nearest fallback}
The results of \ISRT{} showed that long cross-building jumps cost more than they save, while \ESRT{}'s ancestor walk keeps the robot local. \HSRT{} therefore first applies the ancestor rule of \cref{alg:esrt} and only if no ancestor qualifies selects the \emph{nearest} (by planned path length) non-exhausted node whose gain exceeds a fixed floor $G_{\min}$ (\cref{alg:select}). The robot returns home only when no node in the tree qualifies. Path lengths to all nodes come from one Dijkstra expansion on the inflated occupancy grid~\cite{hart1968astar}.

\begin{algorithm}[t]
\caption{\textsc{Select}$(q_{\mathrm{curr}})$ in \HSRT}\label{alg:select}
\begin{algorithmic}[1]
\State $n \gets q_{\mathrm{curr}}.\mathit{parent}$
\While{$n\neq\varnothing$} \Comment{ancestor rule (locality)}
  \If{$\neg n.\mathit{exhausted} \wedge G(n)\ge G_{\min}$} \Return $n$ \EndIf
  \State $n\gets n.\mathit{parent}$
\EndWhile
\State $\mathcal{C}\gets\{n\in\mathcal{T}: \neg n.\mathit{exhausted},\ G(n)\ge G_{\min}\}$
\If{$\mathcal{C}=\varnothing$} \Return $\varnothing$ \Comment{go home} \EndIf
\State $d(\cdot)\gets$ \textsc{Dijkstra}(map, robot position)
\State mark $n\in\mathcal{C}$ with $d(n)=\infty$ exhausted
\State \Return $\arg\min_{n\in\mathcal{C}} d(n)$
\end{algorithmic}
\end{algorithm}

\subsection{Lookahead, occlusion-aware gain}
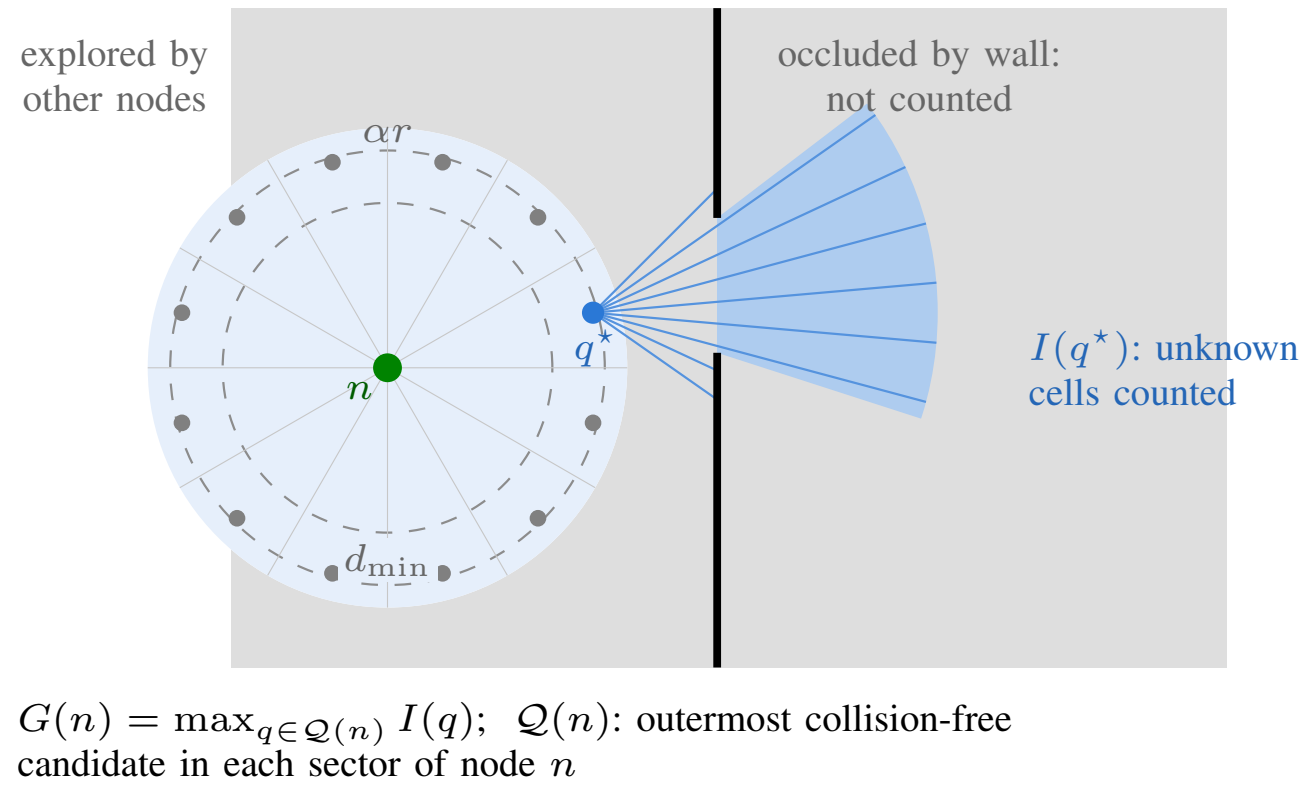
\begin{figure}[t]
\centering
\resizebox{\columnwidth}{!}{
\begin{tikzpicture}[x=0.95cm,y=0.95cm,>=stealth, font=\scriptsize]
  \def\R{2.3}                      
  \coordinate (q) at (15:1.42);    
  \fill[black!13] (-2.6,-2.0) rectangle (5.6,2.4);
  \fill[white] (-2.6,-2.0) rectangle (-1.05,2.4);
  \fill[white] (0,0) circle (1.6);
  \fill[lsrblue!14] (0,0) circle (1.6);
  \begin{scope}
    \clip (2.2,-2.0) rectangle (5.6,2.4);
    \clip (q) circle (\R);
    \fill[hblue!38] (q) -- ($(q)!8!(2.2,1.0)$) -- ($(q)!8!(2.2,0.1)$) -- cycle;
  \end{scope}
  \foreach \a in {-35,-25,...,45} {
    \pgfmathsetmacro{\yy}{0.3675+(2.2-1.372)*tan(\a)}
    \pgfmathparse{(\yy>0.1 && \yy<1.0) ? 1 : 0}
    \ifnum\pgfmathresult=1
      \draw[hblue!80, thin] (q) -- ++(\a:\R);
    \else
      \draw[hblue!80, thin] (q) -- (2.2,\yy);
    \fi
  }
  \draw[line width=1.4pt] (2.2,-2.0) -- (2.2,0.1) (2.2,1.0) -- (2.2,2.4);
  \draw[black!45, dashed] (0,0) circle (1.1);
  \draw[black!45, dashed] (0,0) circle (1.45);
  \foreach \t in {0,30,...,330} \draw[black!22, very thin] (0,0) -- (\t:1.6);
  \foreach \t in {45,75,...,345} \fill[black!50] (\t:1.42) circle (1.5pt);
  \fill[hblue] (q) circle (2.0pt);
  \node[hblue!85!black, anchor=north, inner sep=1.5pt] at ($(q)+(0.02,-0.05)$) {$q^\star$};
  \node[black!60, anchor=south, inner sep=1pt] at (0,1.46) {$\alpha r$};
  \node[black!60, anchor=north, inner sep=1pt, fill=lsrblue!14] at (0,-1.13) {$d_{\min}$};
  \fill[treegreen] (0,0) circle (2.6pt);
  \node[treegreen!70!black, anchor=north east, inner sep=1pt] at (-0.05,-0.05) {$n$};
  \node[hblue!85!black, align=left, anchor=west] at (4.15,0.0) {$I(q^\star)$: unknown\\cells counted};
  \node[black!60, align=center] at (3.55,1.95) {occluded by wall:\\not counted};
  \node[black!60, align=center] at (-1.82,1.95) {explored by\\other nodes};
  \node[anchor=north west, align=left] at (-2.6,-2.1) {$G(n)=\max_{q\in\mathcal{Q}(n)} I(q)$; \ $\mathcal{Q}(n)$: outermost collision-free\\candidate in each sector of node $n$};
\end{tikzpicture}}
\caption{Lookahead gain. Candidates of node $n$ lie in the annulus $[d_{\min},\alpha r]$, one per sector. From each candidate, rays on the occupancy grid count unknown cells that would be seen; occupied cells block rays. $G(n)$ is the best candidate's value $I(q^\star)$.}
\label{fig:lookahead}
\end{figure}

The value of revisiting a node is the information its \emph{next} forward step can collect, not what a scan at the node would add; the latter is close to zero because the node has already scanned its own disc. For node $n$ we form candidate set $\mathcal{Q}(n)$: on $n$'s rays at distances $[d_{\min},\alpha r]$, keep points whose footprint clears known obstacles, and take the outermost one in each of 12 angular sectors (\cref{fig:lookahead}). For a point $q$ we cast $K=180$ rays of length $R$ on the current occupancy grid~\cite{elfes1989occupancy}; along a ray, cell $c_k$ is seen with probability $\prod_{l<k}\tau(c_l)$, with $\tau=0$ for occupied, $1-p_u$ for unknown ($p_u=0.1$) and $1$ for free cells. Then
\begin{equation}
I(q)=\sum_{c\in\mathcal{U}}\ \max_{\text{rays through } c}\ \prod_{l<k}\tau(c_l),\qquad G(n)=\max_{q\in\mathcal{Q}(n)} I(q),
\end{equation}
where $\mathcal{U}$ are unknown cells. Unknown space behind walls is not counted, unlike disc-counting gains~\cite{julia2012comparison}. $G$ is measured in cells (5\,cm); $G_{\min}=100$ cells (0.25\,m$^2$) independent of $R$, avoiding the $R^2$ floor that biased \ISRT.

\paragraph*{Caching} Each map or LSR update appends its cell bounding box to a change log. A cached $G(n)$ computed at log version $v$ remains exact unless an entry after $v$ intersects the box of radius $2R$ around $n$, the region that can influence $I(q)$ for $q\in\mathcal{Q}(n)$. With caching, \HSRT{} answered \DevHHitRate\,\% of gain queries from the cache in the development runs. For \ISRT{}, a cache-disabled control produced identical trajectories, confirming that the invalidation rule is exact; guided expansion explicitly invalidates cached gains near each used candidate (\cref{alg:gain}).

\subsection{Guided expansion with map-relaxed validity}
Two further changes address the doorway trap and the randomness of the forward step (\cref{alg:hsrt,alg:gain}). (i)~If $I_{\max}$ random draws fail at a node with $G\ge G_{\min}$, \HSRT{} tries the best collision-free candidate found by the gain computation instead of declaring the node exhausted; a narrow door is otherwise easily missed by random sampling. (ii)~For this guided step and for $G$, the LSR condition in~\eqref{eq:valid} is replaced by an information condition: a candidate inside another node's LSR is admissible if $I(q)\ge G_{\min}$. Used guided candidates are blacklisted within 0.3\,m so that cells that cannot be observed do not cause loops. The random forward step keeps the original rule, so \HSRT{} behaves like SRT in open, unobstructed space.

\begin{algorithm}[t]
\caption{\HSRT{} main loop}\label{alg:hsrt}
\begin{algorithmic}[1]
\Input start $q_{\mathrm{init}}$; parameters $R,\alpha,d_{\min},I_{\max},G_{\min}$
\State $q_{\mathrm{curr}}\gets$ \textsc{AddNode}$(q_{\mathrm{init}})$ \Comment{scan, update map and LSR}
\Loop
  \If{$\neg q_{\mathrm{curr}}.\mathit{exhausted}$}
    \State $q\gets$ \textsc{RandomCandidate}$(q_{\mathrm{curr}}, I_{\max})$ \Comment{SRT}
    \If{$q=\varnothing$} $q\gets$ \textsc{GuidedCandidate}$(q_{\mathrm{curr}})$ \EndIf
    \If{$q\neq\varnothing$}
      \State \textsc{MoveStraight}$(q)$; $q_{\mathrm{curr}}\gets$ \textsc{AddNode}$(q)$; \textbf{continue}
    \EndIf
    \State $q_{\mathrm{curr}}.\mathit{exhausted}\gets\mathrm{true}$
  \EndIf
  \State $n\gets$ \textsc{Select}$(q_{\mathrm{curr}})$ \Comment{\cref{alg:select}}
  \If{$n=\varnothing$} \textbf{break} \EndIf
  \If{\textsc{Approach}$(n)$ fails} $n.\mathit{exhausted}\gets\mathrm{true}$ \Else\ $q_{\mathrm{curr}}\gets n$ \EndIf
\EndLoop
\State \textsc{Approach}$(q_{\mathrm{init}})$
\end{algorithmic}
\end{algorithm}

\begin{algorithm}[t]
\caption{\textsc{GuidedCandidate}$(n)$ with map-relaxed validity}\label{alg:gain}
\begin{algorithmic}[1]
\State $P\gets$ points on $n$'s rays, $d\in[d_{\min},\alpha r]$ (no LSR test)
\State remove points within 0.3\,m of used guided candidates
\State $\mathcal{Q}\gets$ per 10$^\circ$ sector, the outermost $q\in P$ with \textsc{MotionOK}$(n,q)$
\State $q^\star\gets\arg\max_{q\in\mathcal{Q}} I(q)$
\If{$\mathcal{Q}=\varnothing \vee I(q^\star)<G_{\min}$} \Return $\varnothing$ \EndIf
\State record $q^\star$ as used; invalidate cached gains near $q^\star$
\State \Return $q^\star$
\end{algorithmic}
\end{algorithm}

\subsection{Safety on a real-size robot}
The original method treats the robot as a point inside its LSR. For the 0.21\,m TurtleBot3 every method in this study (baselines included) additionally requires the straight motion to keep a clearance of $r_{\mathrm{robot}}+0.03$\,m plus 0.75 cell from occupied cells and from the LSR boundary chords between consecutive lidar hits; the chords stand in for surfaces seen at grazing incidence, where hit points are sparse. Planned paths use a map inflated by the same radius plus one cell, followed by line-of-sight smoothing.

\begin{table*}[t]
\centering
\caption{Pre-registered held-out test (\NHeldSeeds{} paired seeds per row). Means of coverage $C$ and exploration time ET. Endpoint wins (\cmark) require a Holm-adjusted one-sided Wilcoxon $p<0.05$: (1) $C$: \HSRT$>$\ESRT; (2) ET: \HSRT$<$SRT with non-inferior $C$; (3) T90: \HSRT$<$\ESRT.}
\label{tab:heldout}
\setlength{\tabcolsep}{4pt}
\begin{tabular}{@{}lc cccc cccc ccc@{}}
\toprule
& & \multicolumn{4}{c}{Coverage $C$ [\%]} & \multicolumn{4}{c}{Exploration time ET [s]} & \multicolumn{3}{c}{Endpoint}\\
\cmidrule(lr){3-6}\cmidrule(lr){7-10}\cmidrule(l){11-13}
World & $R$ [m] & SRT & \ESRT & Frontier & \HSRT & SRT & \ESRT & Frontier & \HSRT & 1 & 2 & 3\\
\midrule
BSP-101 & 1 & 75.6 & 71.6 & 100.0 & \textbf{93.0} & 2117 & 1444 & 2210 & \textbf{1758} & \cmark & \xmark & \cmark \\
BSP-101 & 2 & 55.5 & 40.9 & 99.9 & \textbf{88.9} & 882 & 527 & 1893 & \textbf{1022} & \cmark & \xmark & \cmark \\
BSP-101 & 3.5 & 39.0 & 29.8 & 99.8 & \textbf{99.9} & 474 & 280 & 3162 & \textbf{982} & \cmark & \xmark & \cmark \\
\midrule
BSP-202 & 1 & 85.1 & 86.5 & 100.0 & \textbf{95.9} & 2323 & 1667 & 1959 & \textbf{1714} & \cmark & \cmark & \cmark \\
BSP-202 & 2 & 68.6 & 67.7 & 99.9 & \textbf{96.6} & 998 & 780 & 1536 & \textbf{1018} & \cmark & \xmark & \cmark \\
BSP-202 & 3.5 & 79.6 & 70.4 & 99.9 & \textbf{97.3} & 868 & 589 & 2494 & \textbf{841} & \cmark & \xmark & \cmark \\
\midrule
BSP-303 & 1 & 74.9 & 65.9 & 100.0 & \textbf{86.5} & 2064 & 1280 & 2026 & \textbf{1607} & \cmark & \xmark & \cmark \\
BSP-303 & 2 & 52.6 & 50.2 & 99.9 & \textbf{84.2} & 794 & 598 & 1563 & \textbf{911} & \cmark & \xmark & \cmark \\
BSP-303 & 3.5 & 51.0 & 39.4 & 99.9 & \textbf{100.0} & 595 & 349 & 2753 & \textbf{890} & \cmark & \xmark & \cmark \\
\midrule
Warehouse & 1 & 99.9 & 99.8 & 100.0 & \textbf{99.8} & 2727 & 1962 & 1973 & \textbf{1837} & \xmark & \cmark & \cmark \\
Warehouse & 2 & 99.9 & 98.2 & 99.9 & \textbf{100.0} & 1511 & 1171 & 1817 & \textbf{1070} & \cmark & \cmark & \cmark \\
Warehouse & 3.5 & 99.8 & 89.4 & 99.8 & \textbf{99.9} & 1236 & 844 & 4315 & \textbf{1103} & \cmark & \cmark & \cmark \\ 
\bottomrule
\end{tabular}
\end{table*}

\begin{figure*}[t]
\centering
\includegraphics[width=\textwidth]{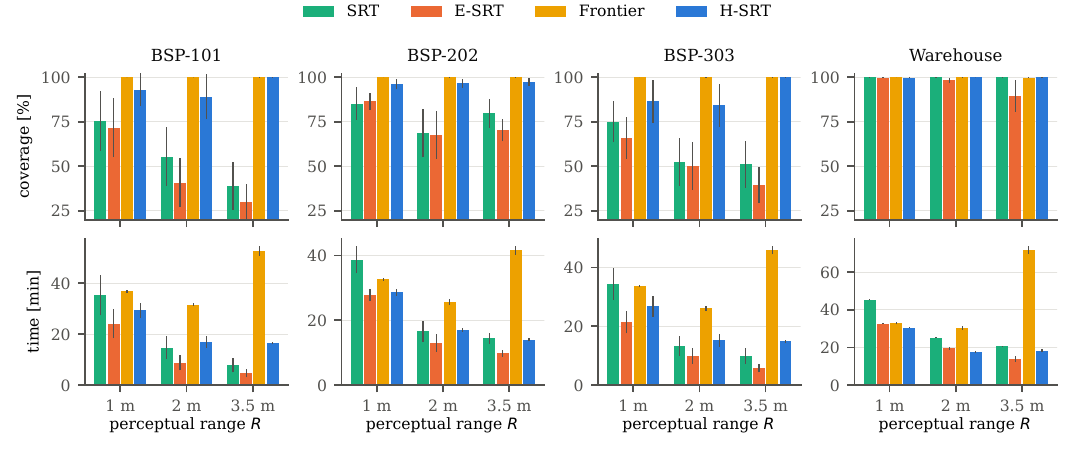}
\caption{Held-out worlds: mean coverage (top) and exploration time (bottom) with 95\,\% confidence intervals, \NHeldSeeds{} paired seeds per bar.}
\label{fig:heldout}
\end{figure*}

\section{Experimental Setup}\label{sec:setup}
\paragraph*{Platform} \cref{tab:robot} lists the robot and sensor model. In MuJoCo the base moves on planar joints driven by velocity actuators that receive unicycle commands, so the differential-drive constraint holds while wall contacts are simulated; the lidar is a fan of 360 rays from a site 0.172\,m above the floor. Unlike~\cite{elhussieny2013}, the robot is non-holonomic: it turns in place, then drives. A planar backend with identical geometry, exact ray--box intersection, the same noise model and the same controller was used to run the experiments reported below. 

\begin{table}[t]
\centering
\caption{Robot and sensor model (ROBOTIS TurtleBot3 Burger~\cite{turtlebot3})}
\label{tab:robot}
\small\setlength{\tabcolsep}{4pt}
\begin{tabular}{@{}ll@{}}
\toprule
Footprint radius; wheel base & 0.105\,m; 0.160\,m\\
Max.\ speed (linear; angular) & 0.22\,m/s; 2.84\,rad/s\\
Lidar LDS-01 & 360 rays, 0.12--3.5\,m, $\sigma{=}1$\,cm\\
Perceptual range $R$ & 1, 2, 3.5\,m\\
Map; control rate & 5\,cm log-odds grid; 20\,Hz\\
SRT parameters & $\alpha{=}0.9$, $d_{\min}{=}0.7$\,m, $I_{\max}{=}100$\\
\bottomrule
\end{tabular}
\end{table}

\begin{figure}[t]
\centering
\includegraphics[width=\columnwidth]{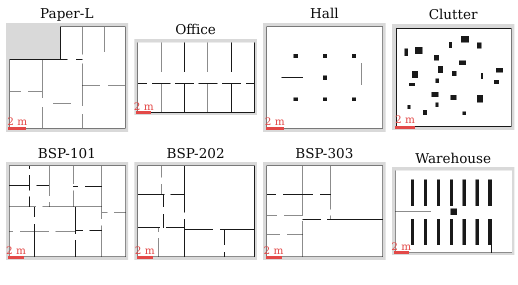}
\caption{Environments (black: walls; white: free space to explore). Top: development worlds used during design (Paper-L approximates the environment of~\cite{elhussieny2013}). Bottom: held-out worlds (procedural BSP buildings with one 1\,m door per partition, and a warehouse) used only for the pre-registered test.}
\label{fig:worlds}
\end{figure}

\paragraph*{Environments and protocol} Four \emph{development} worlds were used while designing \HSRT{}; four \emph{held-out} worlds were generated afterwards and not run until the test was frozen (\cref{fig:worlds}). Before the held-out runs we recorded the hypotheses, endpoints, decision rules and SHA-256 fingerprints of the code and analysis script. Each seed fixes the start pose and random stream for all methods, giving paired samples; \NHeldSeeds{} seeds per world and range.

\paragraph*{Endpoints} (1) final coverage $C$ of the reachable free space, \HSRT{} $>$ \ESRT; (2) exploration time ET, \HSRT{} $<$ basic SRT with coverage non-inferior by 0.5 points; (3) time to 90\,\% coverage (T90, censored at 2\,h), \HSRT{} $<$ \ESRT. Each is tested with a one-sided Wilcoxon signed-rank test~\cite{wilcoxon1945} per world and range, Holm-corrected over the 12 conditions~\cite{holm1979}, $\alpha=0.05$.

\section{Results}\label{sec:results}
\subsection{Development worlds}
\cref{tab:dev} summarizes the \NDevRuns{} development runs. \ESRT{} averaged \DevECov\,\% coverage (as low as \DevEMinCov\,\% in single runs) and fell below 95\,\% in \DevEFail\,\% of runs, almost all in the two multi-room worlds. \ISRT{} did not fix this (\DevICov\,\% mean coverage, \DevIFail\,\% of runs below 95\,\%; \DevIET\,min vs.\ \DevEET\,min mean time). \HSRT{} reached \DevHCov\,\% in \DevHET\,min on average, the frontier planner \DevFCov\,\% in \DevFET\,min. Without guided expansion (\HSRT-ng) coverage dropped to \DevHngCov\,\%. These numbers informed the design and are \emph{not} evidence for it.

\subsection{Held-out test}
\begin{figure}[!t]
\centering
\includegraphics[width=\columnwidth]{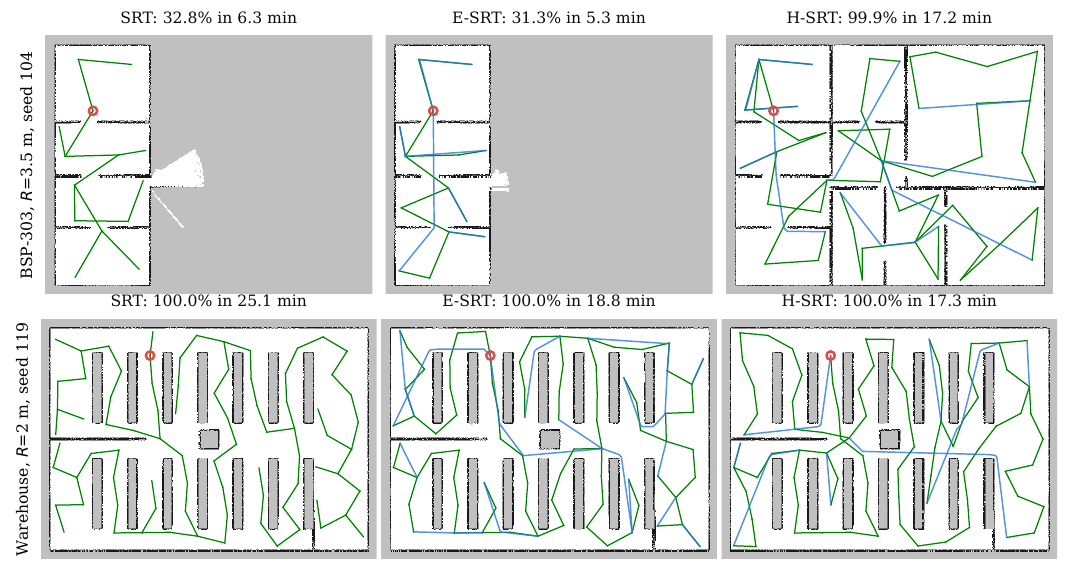}
\caption{Final maps and trees for SRT, \ESRT{} and \HSRT{}. Top: BSP-303 ($R=3.5$\,m, seed 104), where SRT and \ESRT{} stop with most rooms unexplored (doorway trap). Bottom: warehouse ($R=2$\,m, seed 119), where all methods are nearly complete. Titles give final coverage and exploration time.}
\label{fig:snapshots}
\end{figure}

\begin{figure}[!t]
\centering
\includegraphics[width=\columnwidth]{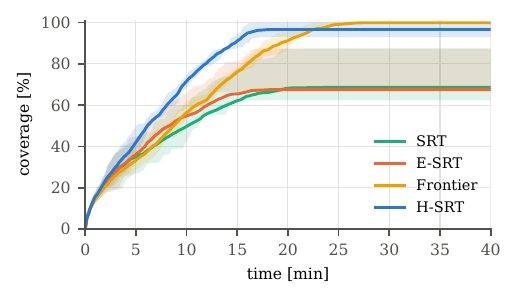}
\caption{Coverage over time in BSP-202 at $R=2$\,m (mean and interquartile band over 20 held-out seeds). Curves end at their final value once a run returns home.}
\label{fig:curves}
\end{figure}

\cref{tab:heldout,fig:heldout} give the confirmatory results. \HSRT{} covered more than \ESRT{} in \EOneWins{}/12 conditions and reached 90\,\% coverage sooner in \EThreeWins{}/12. Pooled over all \NHeldRuns{} runs, mean coverage was \CovH\,\% (\HSRT), \CovE\,\% (\ESRT), \CovS\,\% (SRT) and \CovF\,\% (Frontier); runs below 95\,\% coverage were \FailH, \FailE, \FailS{} and \FailF\,\%, respectively. The final maps in \cref{fig:snapshots} illustrate the doorway-trap failure in a BSP building and the near-complete warehouse runs; the coverage-time curves for BSP-202 at $R=2$\,m are shown in \cref{fig:curves}. Endpoint~2 was met in only \ETwoWins{}/12 conditions: in the BSP buildings basic SRT also stops early, so \HSRT{} spends more time because it explores more. In the warehouse, where all methods are nearly complete at $R\le2$\,m, \HSRT{} was faster than \ESRT{} (median $\WHOnePct$\,\% at $R=1$\,m and $\WHTwoPct$\,\% at $R=2$\,m; faster \emph{and} at least as complete in \WHOneBoth{} and \WHTwoBoth{} of 20 seeds; two-sided Wilcoxon $p=\WHTwoP$ at $R=2$\,m, a secondary analysis). The frontier planner remained the most complete method but needed $\FvsHtime\times$ the mean time of \HSRT{}; in our implementation its time grew with $R$, the opposite of the SRT-family methods.

\subsection{Ablations}
Removing guided, map-relaxed expansion (\HSRT-ng) drops held-out coverage from \CovH{} to \CovHng\,\%, and keeping the original gain (\HSRT-p) behaves almost exactly like \ESRT{} (\CovHp\,\% vs.\ \CovE\,\%). The improvement therefore comes from the map-based admissibility of candidates, with the selection rule mainly affecting time.

\section{Discussion and Limitations}
\HSRT{} removes the dominant failure of SRT-family backtracking, but it is not a complete explorer: it still ended below 95\,\% coverage in \FailH\,\% of held-out runs, all in the BSP buildings and mostly at $R\le 2$\,m; we have not yet analysed these residual failures in detail. Its time advantage over \ESRT{} is limited to environments where \ESRT{} itself completes. All reported numbers come from the planar backend; the MuJoCo backend shares geometry, sensor and controller but adds contact dynamics, and its results remain to be reported. Localization is assumed perfect and environments are static. Parameters ($p_u$, $G_{\min}$, sector count) were fixed during development and not tuned on the held-out worlds. A natural extension is to replace the hand-set admissibility and selection rules with predictive or learned planners, as has been done for growing robots with model predictive control~\cite{elhussieny2023plant} and for continuum robots with learning from demonstration~\cite{seleem2018continuum}.

\section{Conclusion}
Backtracking strategies for SRT exploration should be compared at equal completeness. Under that constraint, global utility selection did not improve on the ancestor-based \ESRT{}, and \ESRT{}'s savings largely reflected rooms it never entered. The hybrid \HSRT{}, with an occlusion-aware lookahead gain and map-relaxed guided expansion, covered substantially more of four unseen environments and reached 90\,\% coverage sooner in all tested conditions, at the cost of longer total time where competing methods quit early.

\IfFileExists{IEEEtran.bst}{\bibliographystyle{IEEEtran}}{\bibliographystyle{ieeetr}}
\bibliography{refs}

\end{document}